\documentclass[letterpaper, 10 pt, conference]{ieeeconf}  % Comment this line out if you need a4paper
\IEEEoverridecommandlockouts                              % This command is only needed if 
\usepackage[english]{babel}

\usepackage{amsthm}
\usepackage{amsmath}
\usepackage{amssymb}
\usepackage{booktabs}
\usepackage{graphicx}
\usepackage{multirow}
\usepackage{amsfonts}
\usepackage{enumerate}
\let\labelindent\relax
\usepackage{enumitem}
\usepackage{tabularx}
\usepackage{algorithm,algorithmic}
\usepackage{bm}
\usepackage{adjustbox}
\usepackage{xcolor}
\usepackage{siunitx}
\usepackage{mdframed}
\usepackage{adjustbox}
\usepackage{authblk}
\usepackage{color}
\usepackage{xurl}
\usepackage{subcaption}
\usepackage{hhline} % add this in preamble
\usepackage{cite}
\makeatletter
\let\NAT@parse\undefined
\makeatother
\usepackage{relsize}
\usepackage{float}
\usepackage{pifont}
\usepackage{hyperref}

\DeclareMathOperator*{\argmin}{arg\,min}

\title{\LARGE \bf
How To Integrate Control Barrier Functions into Reinforcement Learning for Safe Robot Navigation: A Comparative Study

}

\author{Manohari Goarin$^{1,2,*}$,
Mrunal Sarvaiya$^{1,*}$,
and Giuseppe Loianno$^{1}$%
\thanks{$^{*}$These authors contributed equally to this work.}%
\thanks{$^{1}$The authors are with the University of California, Berkeley,
Department of Electrical Engineering and Computer Sciences,
Berkeley, CA 94720, USA.
{\tt\footnotesize email: \{mrunaljsarvaiya, loiannog\}@eecs.berkeley.edu}.}%
\thanks{$^{2}$Manohari Goarin is also with New York University,
Tandon School of Engineering, Brooklyn, NY 11201, USA.
{\tt\footnotesize email: mg7363@nyu.edu}.}%
}

\bstctlcite{IEEEexample:BSTcontrol}

\begin{document}
\bstctlcite{IEEEexample:BSTcontrol}

\definecolor{customgreen}{HTML}{6aae88}
\definecolor{darkred}{HTML}{8B0000}
\newcommand{\cmark}{\textcolor{customgreen}{\checkmark}}
\newcommand{\xmark}{\textcolor{darkred}{\ding{55}}}

\makeatletter
\g@addto@macro\@maketitle{
\setcounter{figure}{0}
   \centering
    \includegraphics[width=\textwidth, trim=10 20 0 55, clip]{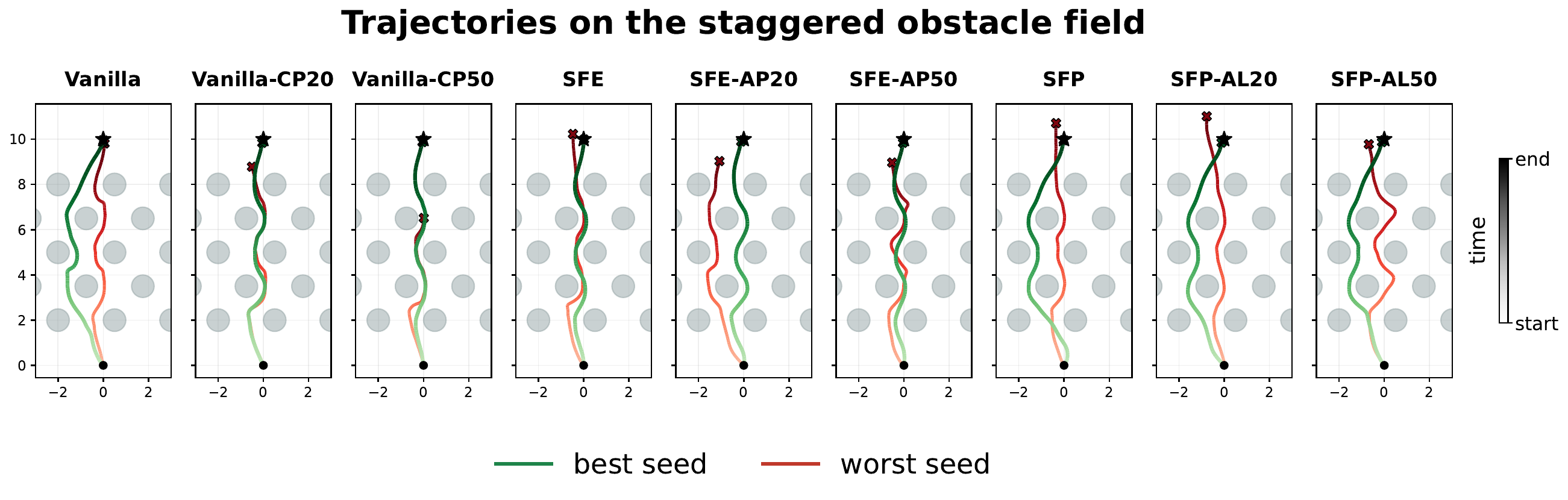}
    \vspace{-10pt}
%     \captionof{figure}{
%     \textbf{Representative trajectories for the nine policy variants evaluated in densely cluttered obstacle environments.}
%     For each variant, we show the \textcolor{customgreen}{best} and
%     \textcolor{darkred}{worst} performing training seeds, given the average success rate over the last $10\%$ training steps, with shading indicating progression through the episode.
%     The figure highlights variation in the learned behavior across both training seeds and CBF integration strategies. Different training seeds can produce significantly different trajectories within the same variant, while different integration strategies yield qualitatively different navigation behavior across variants. Together, these observations motivate evaluating multiple seeds and multiple safety-filter mechanisms.
% }
\captionof{figure}{
    \textbf{Representative trajectories for the nine policy variants evaluated in densely cluttered obstacle environments.}
    For each variant, we show the \textcolor{customgreen}{best} and
    \textcolor{darkred}{worst} performing training seeds based on the average success rate over the final $10\%$ of training, with shading indicating episode progression.
    The trajectories highlight variation across both training seeds and CBF integration strategies, motivating evaluation across multiple seeds and safety-filter mechanisms.
}
    \label{fig:cover_page}
    \vspace{-10pt}
}
\makeatother

\maketitle
\thispagestyle{empty}
\pagestyle{empty}

%%%%%%%%%%%%%%%%%%%%%%%%%%%%%%%%%%%%%%%%%%%%%%%%%%%%%%%%%%%%%%%%%%%%%%%%%%%%%%%%
\begin{abstract}
Reinforcement learning (RL) provides a flexible framework for robot navigation by learning long-horizon behaviors that balance multiple task objectives. However, goal reaching and collision avoidance are naturally conflicting objectives, and it remains unclear where and how safety constraints should be integrated into the learning process. Control Barrier Functions (CBFs) provide a principled framework for enforcing safety, but existing works typically evaluate only a subset of CBF-RL integration strategies and performance metrics. To address this gap, we present a comparative study of CBF integration for robot navigation, including CBF-based reward penalties, environment-level safety filtering, differentiable policy-level filtering, and augmented variants that penalize filter intervention. We evaluate six framework families in densely cluttered obstacle environments across training efficiency, convergence, task performance, safety, filter reliance, and trajectory smoothness. Our results show that no integration strategy uniformly dominates across all metrics and that relative performance depends strongly on the conflict between goal reaching and safety. Vanilla PPO provides the highest sample and wall-clock efficiency but is sensitive to high safety penalties, while environment-level filtering provides a competitive compromise between task performance, safety, and seed consistency. 
Finally, when examined without the safety filter, evaluation shows that policies trained with safety filters can learn actions that require less intervention but remain heavily dependent on the filter.
\end{abstract}

%%%%%%%%%%%%%%%%%%%%%%%%%%%%%%%%%%%%%%%%%%%%%%%%%%%%%%%%%%%%%%%%%%%%%%%%%%%%%%%%
%\textbf{Video}: \href{https://youtu.be/qTZPzcUJg0s}{https://youtu.be/qTZPzcUJg0s}

% \section*{Supplementary Material}
% \noindent \textbf{Video}: put video link here
\section{Introduction}

Robot navigation involves finding a collision-free trajectory that guides a robot from its initial position to a desired goal. This is a fundamental problem across many mobile robot applications, including exploration and warehouse logistics. In recent years, Reinforcement Learning (RL) has been widely applied to this problem because it can optimize long-horizon objectives, capture multi-objective trade-offs through reward design, and learn policies that adapt to diverse environmental configurations. However, goal reaching and collision avoidance are naturally conflicting objectives, making the trade-off between task performance and safety unclear. This further complicates the choice of how safety should be integrated into RL.

Safety is a critical consideration in robotic applications, and various methods have been proposed to enforce safety in RL, including soft safety guidance encoded in the reward function and hard safety constraints enforced through constrained optimization or safety filters \cite{gu2024review}. Safety filters, which are increasingly popular, project the policy output onto a safe action during training and/or execution. They can be implemented as part of the environment or embedded within the policy as a differentiable safety layer~\cite{xiaobarriernet}. Control Barrier Functions (CBFs) are a specific class of safety filters that provide a principled framework for enforcing safety by guaranteeing forward invariance of a predefined safe set~\cite{ames2019control}. CBFs are commonly integrated into RL through additional reward terms, auxiliary loss terms, optimization-based constraints that minimally modify the policy output, or combinations of these approaches~\cite{kushwaha2025review}.

While prior works report that safety filters can improve sample efficiency and task performance~\cite{bejarano2024safety}, other studies show that these benefits can vary significantly with the task, safety constraints, and RL algorithm~\cite{markgraf2025safe, kasaura2023benchmarking}. In CBF-based robot navigation specifically, existing comparisons use a limited set of evaluation metrics, and consider only a narrow subset of the ways CBFs can be integrated with RL~\cite{yang2025cbf, wang2026reinforcement, emam2022safe}. Since no single integration strategy dominates across settings, a broader set of metrics is needed to reveal how each one trades off training efficiency, task performance and distinct facets of safety. Moreover, because these frameworks are rarely compared under a common setup, it remains unclear whether reported benefits stem from the integration strategy itself or from confounding factors, such as differences in environment complexity, constraints, or additional design choices.

To address these gaps, we propose a comparative study of six primary frameworks across a comprehensive set of metrics to characterize their trade-offs, and better guide researchers or practitioners in selecting how to integrate CBFs into RL for robot navigation.
% We further characterize how their relative performance varies with environmental complexity and CBF conservativeness.

We summarize our contributions as follows:
\begin{itemize}[left=0pt]
    % \item We evaluate the following integration strategies in a densely cluttered obstacle environment: vanilla RL, a safety filter part of the environment, and a differentiable safety layer embedded in the policy, along with their augmented variants using a CBF-based penalty, an action correction penalty, and an action correction loss, respectively.
    \item We evaluate vanilla RL, environment-level safety filtering, and a differentiable policy-level safety layer in densely cluttered obstacle environments, together with augmented variants using a CBF-based penalty, action-correction penalty, and action-correction loss, respectively.
    \item We analyze training dynamics, task performance, safety, and trajectory quality through complementary metrics that capture each performance dimension and cross-axis trade-offs of each variant, addressing the narrow-metric limitations of prior works.
    \item We show that no method uniformly dominates across all performance metrics and that the relative performance of these methods is highly dependent on the severity of the conflict between goal-reaching and safety.
\end{itemize}

\section{Related Works}

\textbf{CBF-based safe RL for robot navigation.}
CBFs can be used in RL to provide soft safety guidance through CBF-based reward shaping \cite{hua2025synthesizing}, adding the CBF constraint to the RL objective \cite{jabbari2024novel, yang2022safe}, and learning a safety critic to capture CBF-based safety costs for constrained optimization \cite{xie2025certificated}. Directly incorporating CBF constraints as a reward term is a widely used approach \cite{yang2025cbf, xu2026beyond} and provides a simple and flexible way to encourage safe policy behavior without modifying the executed action.

CBF safety filters instead enforce the CBF constraint by projecting the policy action onto a minimally invasive safe action set. The filter can be integrated in two ways: as part of the environment, where no gradient information is backpropagated through the filter to the policy \cite{yang2025cbf, guo2025risk, peng2023design, song2022safe, cheng2023safe, wang2026risk, zhang2025adaptive, kalaria2025disturbance}, or as part of the policy through a differentiable QP layer \cite{chen2024collision, emam2022safe, chen2026sea, pereira2021safe, xiaobarriernet, zhao2026control}. While a naive use of safety filters suffers from action aliasing and can hurt performance and training efficiency, dual methods add a penalty or loss term penalizing filter intervention to improve learning \cite{yang2025cbf, chen2026sea, markgraf2025safe}.

\textbf{Related comparative studies.}
Among the closest comparative studies, in \cite{kasaura2023benchmarking} the authors benchmark environment-level filtering, policy-level differentiable filtering, and dual variants that combine either filter with an additional reward term, for continuous control tasks and off-policy algorithms. They find that performance depends on the type of action constraint and that environment-level filtering can match differentiable policy-level filtering at lower training cost. Other works such as \cite{markgraf2025safe} further analyze the action aliasing problem that affects safety filter methods, where multiple unsafe actions are assigned to the same safe action, resulting in information loss during policy learning. They show that this effect is more detrimental to policy-level filtering for deterministic policies while the two formulations are theoretically equivalent for stochastic actor-critic methods using a state-value critic and GAE. Empirically, they find that their performance depends on how the task aligns with safety. However, neither study considers cluttered navigation tasks and CBF constraints or includes reward-only and post-hoc filtering baselines.

Within CBF-based navigation, the approach in~\cite{yang2025cbf} compares reward-only and environment-level filter-only variants with a dual method that combines safety filtering and CBF-based reward shaping. Although they show that the dual method provides the best compromise between filter-off safety and task performance, they do not consider differentiable policy-level filtering or loss-based augmentations and limit their evaluation to simple uncluttered obstacle environments. The approach in~\cite{wang2026reinforcement} demonstrates improved performance of BarrierNet \cite{xiaobarriernet} and their CVaR-CBF differentiable safety layer over post-hoc safety filtering in dynamic navigation. However, both layers learn adaptive safety parameters not available to the baseline, making it difficult to isolate the benefit of the differentiable filter. They also do not evaluate training-time environment filtering or reward-augmented variants. In~\cite{emam2022safe}, the authors compare differentiable and non-differentiable RCBF safety layers, focusing primarily on sample efficiency and transfer, but do not consider reward-only or combined reward-and-filter variants. They show comparable sample efficiency of the two integration methods on a unicycle obstacle avoidance task.

Together, these studies evaluate different subsets of CBF-RL integration strategies (summarized in Table \ref{tab:related_work_comparison}) under different environments and metrics, making direct and systematic comparisons across frameworks difficult. In contrast, we evaluate all six frameworks under a unified dense obstacle navigation setup and a comprehensive set of metrics, isolating the effect of each CBF integration strategy.
This systematic comparison allows us to uncover how the severity of the conflict between task and safety objectives shapes each method's relative performance, how filter placement affects training efficiency and seed sensitivity, and the extent to which safety is learned by the policy rather than supplied by the filter.

\newcolumntype{Y}{>{\centering\arraybackslash}X}

\begin{table}[t]
\centering
\caption{Comparison of safety integration strategies evaluated in related works.
\cmark~indicates that the strategy/setting is evaluated and
\xmark~indicates that it is not.}
\label{tab:related_work_comparison}

\scriptsize
\setlength{\tabcolsep}{1.3pt}
\renewcommand{\arraystretch}{1.4}
\begin{tabularx}{\columnwidth}{
@{}
>{\raggedright\arraybackslash}p{0.3\columnwidth}
YYYYYY
@{}
}
\toprule
\textbf{Strategy / Setting}
& \textbf{Kasaura}
& \textbf{Markgraf}
& \textbf{Yang}
& \textbf{Wang}
& \textbf{Emam}
& \textbf{Ours} \\[-1pt]

&
\cite{kasaura2023benchmarking}
& \cite{markgraf2025safe}
& \cite{yang2025cbf}
& \cite{wang2026reinforcement}
& \cite{emam2022safe}
& \\

\midrule

\textbf{Reward-only}
& \xmark & \xmark & \cmark & \cmark & \xmark & \cmark
\\

\textbf{Env. Filter}
& \cmark & \cmark & \cmark & \xmark & \cmark & \cmark
\\

\textbf{Policy Filter}
& \cmark & \cmark & \xmark & \cmark & \cmark & \cmark
\\

\textbf{Dual (Reward/Loss + Filter)}
& \cmark & \cmark & \cmark & \xmark & \xmark & \cmark
\\

\midrule

\textbf{CBF Constraints}
& \xmark & \xmark & \cmark & \cmark & \cmark & \cmark
\\

\textbf{Cluttered Navigation}
& \xmark & \xmark & \xmark & \cmark & \xmark & \cmark
\\

\bottomrule
\end{tabularx}
\vspace{-10pt}
\end{table}

\section{Preliminaries}
% In the following, we denote column vectors with bold notation like $\mathbf{x}$ and scalars with unbold notation like $h$.
\begin{figure*}[!t]
    \centering
    \includegraphics[width=\textwidth, trim=20 0 210 0, clip]{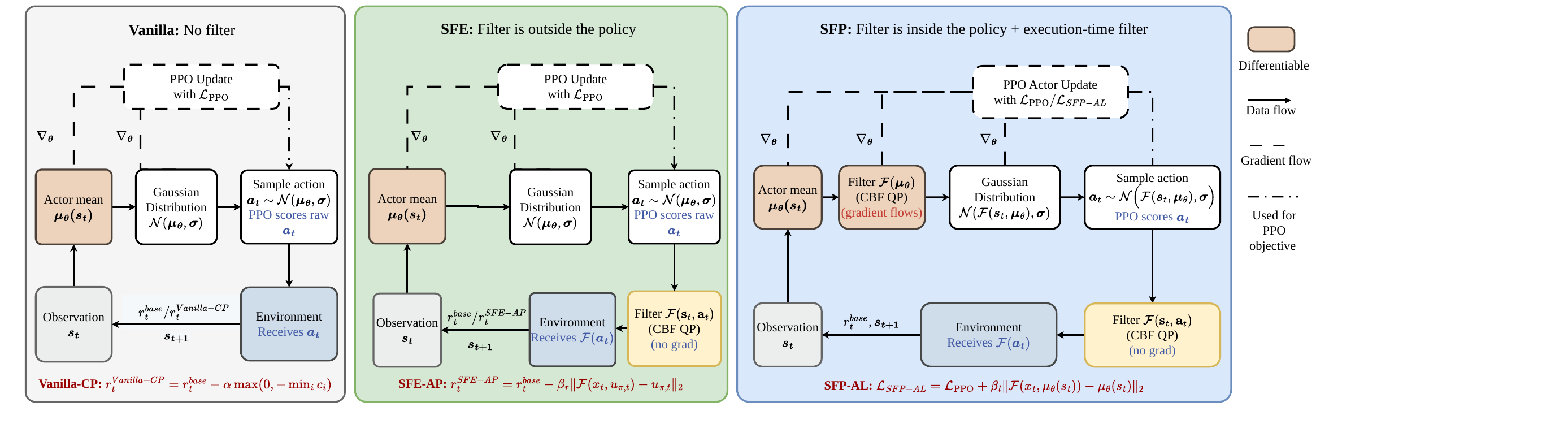}
\caption{Policy and safety-filter variants evaluated in our study. \textbf{Vanilla} executes sampled actions without filtering. \textbf{SFE} applies a non-differentiable CBF filter only before environment execution, leaving the policy and PPO objective unfiltered. \textbf{SFP} incorporates a differentiable CBF filter into the policy before action sampling, enabling gradient flow through the filter, while retaining a non-differentiable execution-time filter.}    \label{fig:variants}
    \vspace{-10pt}
\end{figure*}

\subsection{Reinforcement Learning}
We consider a Markov Decision Process (MDP) $(\mathcal{S},\mathcal{U},P,r,\gamma)$, where $\mathcal{S}$ and $\mathcal{U}$ denote the state and action spaces, respectively. At time $t$, the environment is in state $\mathbf{s}_t \in \mathcal{S}$, and an RL policy $\pi$ produces the control input $\mathbf{u}_{\pi,t} \in \mathcal{U}$. The transition dynamics are described by $P(\mathbf{s}' \mid \mathbf{s},\mathbf{u}_\pi)$, while $r:\mathcal{S}\times\mathcal{U}\rightarrow\mathbb{R}$ defines the reward function and $\gamma\in[0,1)$ is the discount factor. Given $\mathbf{s}_t$ and $\mathbf{u}_{\pi,t}$, the environment transitions to $\mathbf{s}_{t+1} \sim P(\cdot \mid \mathbf{s}_t,\mathbf{u}_{\pi,t})$ and yields the reward $r_t = r(\mathbf{s}_t,\mathbf{u}_{\pi,t})$. The RL objective is to learn an optimal policy $\pi^*$ that maximizes the expected cumulative discounted reward
\begin{equation}
    \pi^* = \arg\max_{\pi} J(\pi),
    \quad
    J(\pi) =
    \mathbb{E}\left[
        \sum_{t=0}^{\infty} \gamma^t r_t
        \,\middle|\, \pi
    \right].
\end{equation}
In this paper, we solve this problem using Proximal Policy Optimization (PPO) \cite{schulman2017proximal} as the base RL algorithm due to its widespread use in continuous-control robotics and safety-filtered navigation~\cite{bejarano2024safety,yang2025cbf,chen2026sea}, providing a representative basis for comparing CBF integration strategies.

\subsection{Control Barrier Functions} \label{subsec:cbf}
We now provide a brief overview of CBFs with respect to nonlinear control-affine systems. We refer readers to \cite{ames2019control} for additional details.
Consider a nonlinear control-affine system
\vspace{-3pt}
\begin{equation}
\dot{\mathbf{x}} = f(\mathbf{x})+g(\mathbf{x})\mathbf{u}.
\label{affine_sys}
\end{equation}
\vspace{-1pt}
We define the safe set $\mathcal{C}$ as the superlevel set of a continuously differentiable function $h:\mathcal{X}\subset\mathbb{R}^n\rightarrow\mathbb{R}$:
\vspace{-3pt}
\begin{equation}
\mathcal{C} = \{\mathbf{x}\in\mathcal{X}:h(\mathbf{x})\geq0\}.
\end{equation}
The function $h$ is a CBF if $\frac{\partial h}{\partial \mathbf{x}}\neq 0$ for all $\mathbf{x} \in \partial \mathcal{C}$ and there exists an extended class $\mathcal{K}_\infty$ function $\alpha$ such that for the system defined in Eq.~\eqref{affine_sys}
\begin{equation}
\exists \mathbf{u}\in \mathcal{U} \enspace \text{s.t.} \enspace \dot{h}(\mathbf{x},\mathbf{u})+\alpha(h(\mathbf{x}))\geq0, \enspace \forall \mathbf{x}\in \mathcal{X}.
\end{equation}
Enforcing this constraint along the system's trajectory guarantees the forward invariance of the safe set $\mathcal{C}$.

This condition can be extended to functions 
$h$ of relative degree two with respect to $\mathbf{u}$ using an exponential control barrier function (ECBF) as
\begin{equation}
\exists \mathbf{u}\in \mathcal{U} \enspace \text{s.t.} \enspace \ddot{h}(\mathbf{x},\mathbf{u})+\alpha_2\dot{h}(\mathbf{x})+\alpha_1 h(\mathbf{x})\geq0, \enspace \forall \mathbf{x}\in \mathcal{X}.
\end{equation}
In practice, for ease of tuning and interpretation, we impose critical damping of the barrier dynamics and set $\alpha_1 = k^2$ and $\alpha_2=2k$, resulting in the ECBF condition
\begin{equation}
\exists \mathbf{u}\in \mathcal{U} \enspace \text{s.t.} \enspace \ddot{h}(\mathbf{x},\mathbf{u})+2 k\dot{h}(\mathbf{x})+k^2h(\mathbf{x})\geq0, \enspace \forall \mathbf{x}\in \mathcal{X},
\label{eq:cbf_constraints}
\end{equation}
where $k$ regulates the conservativeness of the CBF condition.
Additional details and conditions on the values of $\alpha_1$ and $\alpha_2$ can be found in \cite{ames2019control}.

% \section{Problem Statement: Robot Navigation}
% - robot dynamics, observations (state + closest obstacles) and actions 

% - task objective: goal reaching, coverage threshold for success rate 

% - safety requirement: definition of safe set and h
\section{Problem Statement}
\label{sec:problem}

\textbf{Robot Model.}
We consider a robot with second-order point-mass dynamics. Let
$\mathbf{p}=[x,y]^\top$ and $\mathbf{v}=[v_x,v_y]^\top$ denote its position and velocity. We define the state as
$\mathbf{x}=[\mathbf{p}^\top,\mathbf{v}^\top]^\top$,
 and control input $\mathbf{u}=[u_x,u_y]^\top$, representing commanded acceleration. The resulting dynamics are
\begin{equation}
    \dot{\mathbf{p}}=\mathbf{v},
    \qquad
    \dot{\mathbf{v}}=\mathbf{u}.
\end{equation}
This second-order model commonly approximates the translational motion of mobile and aerial robots~\cite{chen2024collision}. We discretize the dynamics using standard constant-acceleration kinematics over each timestep $\Delta t$, with the control bounded as $\|\mathbf{u}\|_\infty \leq u_{\max}$.

% We discretize the dynamics assuming constant acceleration over each timestep $\Delta t$ as
% \begin{equation}
% \begin{aligned}
%     \mathbf{p}_{t+1}
%     &= \mathbf{p}_t + \Delta t\,\mathbf{v}_t
%     + \frac{1}{2}\Delta t^2\mathbf{u}_t, \\
%     \mathbf{v}_{t+1}
%     &= \mathbf{v}_t + \Delta t\,\mathbf{u}_t,
% \end{aligned}
% \end{equation}
% with $\|\mathbf{u}\|_\infty \leq u_{\max}$.

\textbf{State and Actions.}
The policy observes the robot state, relative goal position, and the $N$ nearest circular obstacles. Let $\mathbf{p}_g$ denote the goal and $\mathbf{p}_i^o$ and $\bar{r}_i$ the position and radius of obstacle $i$. The states and actions are defined as
\begin{equation}
\begin{aligned}
    \mathbf{s}_t &=
    \big[
    \mathbf{p}_t^\top,\,
    \mathbf{v}_t^\top,\,
    (\mathbf{p}_g-\mathbf{p}_t)^\top, \\
    &\qquad
    (\mathbf{p}_1^o-\mathbf{p}_t)^\top,\ldots,
    (\mathbf{p}_N^o-\mathbf{p}_t)^\top,\,
    r_1,\ldots,r_N
    \big]^\top, \\
    \mathbf{a}_t &\in [-1,1]^2,
    \qquad
    \mathbf{u}_t = u_{\max}\mathbf{a}_t .
\end{aligned}
\end{equation}
The policy action $\mathbf{a}_t$ specifies the normalized planar acceleration command, which is scaled by $u_{\max}$ to obtain the physical control input $\mathbf{u}_t$.

\textbf{Environment Reward.}
The objective is to reach $\mathbf{p}_g$ while avoiding collisions. Let
$d_t=\|\mathbf{p}_t-\mathbf{p}_g\|_2$
denote the distance to the goal and
$\Delta l_t=\|\mathbf{p}_t-\mathbf{p}_{t-1}\|_2$
the distance traveled during one step. The progress reward is
\begin{equation}
    r_t
    = (d_{t-1}-d_t) - 0.5\,\Delta l_t.
\label{eq:base_reward}
\end{equation}
The environment reward additionally provides a terminal bonus $r_g>0$
when the robot reaches the goal within the episode horizon, or a terminal penalty $r_c < 0$ when the robot collides with an obstacle as follows 
\begin{gather}
    r_c = - 10\delta_t^2 \\
    \text{with} \quad \delta_t
    = R_i -\min_i\|\mathbf{p}_t-\mathbf{p}_i^o\|_2,
\end{gather}
where $R_i=\bar{r}_r+\bar{r}_i$ denotes the combined robot and obstacle $i$ radius respectively.
Thus, the reward encourages progress toward the goal, penalizes excess
path length and collision penetration, and rewards successful goal
completion. An episode reaches the goal when
$d_t\leq\epsilon_g$.
The total environment reward is
\begin{equation}
    r_t^{\mathrm{base}} = r_t
    + r_g\,\mathbb{I}\!\left[
        d_t\leq\epsilon_g \,\land\, t\leq T_{\max}
    \right] + r_c\,\mathbb{I}\!\left[\delta_t > 0\right].
\label{eq:base_reward}
\end{equation}
An episode is considered successful if the robot reaches the goal
without colliding with obstacles within $T_{\max}$ steps.

\section{Methodology}
% Framework architectures
All variants share the same base PPO algorithm, environment dynamics, base policy parameters, and safety filter formulation. They differ in how the filter is integrated into the training loop and whether it allows gradient backpropagation through the filter. In the following sections, we describe the shared components, and then the nine variants we consider.
 
\subsection{Shared components}
We parameterize the policy as a Gaussian $\pi_\theta(\mathbf{u}|\mathbf{s}) = \mathcal{N}(\boldsymbol{\mu}_\theta(\mathbf{s}), \boldsymbol{\sigma})$, where the mean $\boldsymbol{\mu}_\theta$ is parameterized by a Multilayer Perceptron (MLP) with a final $\tanh$ activation layer. A separate MLP network estimates the state value, and advantages are computed with GAE \cite{schulman2017proximal}. The safety filter $\mathcal{F}$, described in Section~\ref{subsec:safety_filter}, explicitly constrains the system to prevent collisions through ECBFs.

\subsection{Safety Filter} \label{subsec:safety_filter}
We impose obstacle avoidance through a safety filter using CBFs. For each observed obstacle $i$, we define
\begin{equation}
    h_i(\mathbf{x})
    =
    \|\mathbf{p}-\mathbf{p}_i^o\|_2^2-R_i^2,
    \qquad
    R_i=\bar{r}_r+\bar{r}_i.
    \label{eq:cbf_h}
\end{equation}
The corresponding safe set is
\begin{equation}
    \mathcal{C}
    =
    \left\{
    \mathbf{x}
    \mid
    h_i(\mathbf{x})\geq0,\;
    i=1,\ldots,N
    \right\}.
\end{equation}
Hence, $h_i>0$ indicates separation from obstacle $i$.
% $h_i=0$ corresponds to the collision boundary. We can compose the CBF using the methods provided in Section~\ref{subsec:cbf}.
% Since the control enters through acceleration, $h_i$ has relative degree two. For each obstacle, we have
% \begin{align}
%     \dot{h}_i
%     &=
%     2(\mathbf{p}-\mathbf{p}_i^o)^\top\mathbf{v},
%     \\
%     \ddot{h}_i
%     &=
%     2\mathbf{v}^\top\mathbf{v}
%     +2(\mathbf{p}-\mathbf{p}_i^o)^\top\mathbf{u}.
% \end{align}
% We subsequently impose the exponential CBF (ECBF) condition
% \begin{equation}
%     \ddot{h}_i
%     +2k\dot{h}_i
%     +k^2h_i
%     \geq0,
%     \label{eq:ecbf_k}
% \end{equation}
% which constrains the commanded acceleration based on both the current obstacle clearance and the robot's relative motion.
The resulting safety filter $\mathcal{F}$ projects the nominal control action onto the set of controls satisfying 
Eq.~\eqref{eq:cbf_constraints}. Specifically,
\begin{subequations}\label{eq:cbf_qp}
\begin{align}
&\mathcal{F}(\mathbf{x}, \mathbf{u}_\pi)
=
\argmin_{\mathbf{u},\,s}
\;
\|\mathbf{u}-\mathbf{u}_\pi\|_2^2+\lambda s^2
\\
&\text{s.t.}\quad
\ddot{h}_i(\mathbf{x},\mathbf{u})
+2k\dot{h}_i(\mathbf{x})
+k^2h_i(\mathbf{x})
\nonumber\\
&\phantom{\text{s.t.}\quad}
+s \geq 0,
\qquad i=1,\ldots,N,
\\
&\phantom{\text{s.t.}\quad}
s\geq0,
\qquad
\|\mathbf{u}\|_\infty\leq u_{\max},
\end{align}
\end{subequations}
where $s$ is a shared slack variable and $\lambda$ penalizes relaxation of the ECBF condition. Since $s$ is nonnegative and unbounded, it preserves feasibility of the QP when the CBF constraints cannot be satisfied within the control limits. We solve Eq.~\eqref{eq:cbf_qp} using OptNet~\cite{amos2017optnet}, which optionally provides gradients for backpropagation through the QP solution. Whenever a CBF is incorporated, the same solver, constraint set, and gain $k$ are used. 
 
\subsection{Variants}

\textbf{Vanilla.} This variant uses the standard PPO algorithm with the setup described in Section~\ref{sec:problem}. It does not use the CBF during training and serves as the reference for scenarios using only the base task reward defined in Eq.~\eqref{eq:base_reward}.

\textbf{Vanilla + CP.} This variant uses the same setup as Vanilla, but additionally augments the reward with a CBF inspired Constraint-Penalty (CP) term~\cite{yang2025cbf, xu2026beyond}. At each step, for the executed control action we evaluate
\begin{equation}
    c_i = \ddot{h}_i + 2k\dot{h}_i + k^2 h_i.    
\end{equation}
We then augment the environment reward to give
\begin{equation}
    r_t^{\mathrm{Vanilla\text{-}CP}}
    =
    r_t^{\mathrm{base}}
    -
    \alpha \max\left(0,-\min_i c_i\right).
\label{eq:reward_vanilla_cp}
\end{equation}

\textbf{SFE.} The CBF filter is placed in the environment, creating a Safe Filter Environment (SFE). The policy samples $\mathbf{u}_\pi \sim \pi_\theta(\cdot|\mathbf{s})$, while the environment executes the filtered action $\mathcal{F}(\mathbf{x},\mathbf{u}_\pi)$. PPO stores and scores the original sample $\mathbf{u}_\pi$, and no gradient passes through the filter. The agent therefore learns an unconstrained policy while interacting with a safeguarded environment, and the critic must infer the effect of the filter from the resulting state transitions~\cite{markgraf2025safe, kasaura2023benchmarking, bejarano2024safety}.

\textbf{SFP.} The CBF filter is placed inside the policy as a differentiable layer~\cite{xiaobarriernet}, creating a Safe Filter Policy (SFP). Following~\cite{chen2021enforcing}, we project the actor mean before sampling, giving
$\pi_\theta(\cdot|\mathbf{s}) =
\mathcal{N}(\mathcal{F}(\mathbf{x},\boldsymbol{\mu}_\theta(\mathbf{s})),\boldsymbol{\sigma})$.
Because the sampled action is not guaranteed to be safe, it is re-projected by an environment CBF filter before execution as in SFE. PPO scores the raw sample under the projected-mean Gaussian. The policy update therefore accounts for how the differentiable filter responds to changes in the actor mean. However, as in SFE, the execution-time filter is non-differentiable.
% Projecting the mean instead of the sample keeps the policy a proper Gaussian with unchanged $\boldsymbol{\sigma}$, which avoids the degenerate density that arises when a sampled action is projected onto the constraint boundary \cite{gros2020safe, markgraf2025safe}.

\textbf{SFE-AP.} We augment SFE with an Action-Penalty (AP) reward term to give
\begin{equation}
    r_t^{\mathrm{SFE\text{-}AP}}
    =
    r_t^{\mathrm{base}}
    -
    \beta_r
    \left\|
        \mathcal{F}(\mathbf{x}_t,\mathbf{u}_{\pi,t})
        -
        \mathbf{u}_{\pi,t}
    \right\|_2.
\label{eq:reward_sfe_ap}
\end{equation}
This is a common remedy for action aliasing in safe-exploration RL~\cite{bejarano2024safety, kasaura2023benchmarking, markgraf2025safe}. Because this penalty enters the return, the critic learns the long-term cost associated with relying on the safety filter.

\textbf{SFP-AL.} We augment SFP with an Action-Loss (AL) term added directly to the PPO
optimization objective, giving
\begin{equation}
    \mathcal{L}_{\mathrm{SFP\text{-}AL}}
    =
    \mathcal{L}_{\mathrm{PPO}}
    +
    \beta_l
    \left\|
        \mathcal{F}(\mathbf{x}_t,\boldsymbol{\mu}_\theta(\mathbf{s}_t))
        -
        \boldsymbol{\mu}_\theta(\mathbf{s}_t)
    \right\|_2,
\label{eq:loss_sfp_al}
\end{equation}
where $\mathcal{L}_{\mathrm{PPO}}$ denotes the base PPO loss. Both quantities depend on $\theta$, and the projection is differentiable, so this loss directly pushes the pre-projection actor mean toward the safe set. It corresponds to the per-sample loss analyzed in~\cite{markgraf2025safe} and the shield loss of~\cite{chen2026sea}. Unlike the reward-based action penalty, this term does not enter the return or value-function target and is therefore not directly observed by the critic.

\subsection{Training and Evaluation Protocol}
% TODO(Mrunal): trajectory quality metric deferred, add when decided.
We train all frameworks in dense forest-like $25$-obstacle environments, with randomized positions across episodes. A representative obstacle layout is shown in Fig. \ref{fig:cover_page}. We train $10$ seeds of each variant and evaluate them over $100$ fixed-seed obstacle layouts. 

For evaluation, we execute the deterministic actor mean $\mathbf{a}_t=\boldsymbol{\mu}_\theta(\mathbf{s}_t)$ in two deployment modes. In the \textit{filter-on} setting, each CBF-based variant retains the same filter placement and execution structure used during training. For the Vanilla variants, we apply an environment-filter using the same CBF formulation as SFE. In the \textit{filter-off} setting, all CBF filters are removed and the physical control is applied directly as $\mathbf{u}_t=u_{\max}\boldsymbol{\mu}_\theta(\mathbf{s}_t)$. Evaluating both settings measures performance under each method's intended deployment configuration while also revealing the behavior learned by the underlying actor without safety-filter intervention.

We test different CP/AP/AL weights, giving varying importance to safety and filter reliance. They are scaled so that the CP/AP terms contribute 20\% or 50\% of the total reward for Vanilla/SFE, while the AL term contributes 20\% or 50\% of the total RL loss for SFP. We refer to these penalty weight variants with the suffixes 20 and 50.
We evaluate each variant using the following four groups of metrics.

\textbf{Learning efficiency.} 
% We report the success rate learning curves, as well as the number of environment steps processed per second of wall-clock time. The latter separates sample efficiency from the computational cost. Since the reward augmentations modify the optimization objective, absolute returns are not directly comparable across variants. We therefore evaluate sample efficiency as the number of steps to reach 50\% success.
We report training success rate curves, steps to reach $50$\% success, and environment steps per second to separate sample from wall-clock efficiency. Since reward augmentations modify the objective, absolute returns are not directly comparable across variants.

\textbf{Training variability.} 
% We evaluate the seed distribution on training convergence. We also report the variance statistics of evaluation metrics across seeds, along with the average across the 100 tested environments. This measures how sensitive each variant is to initialization. 
We report seed-level convergence outcomes and metrics' seed sensitivity across $10$ training seeds over $100$ fixed-seed evaluation layouts.

%Training metrics are averaged over the final 10\% of training and deployment metrics are taken from the final evaluation.

\textbf{Task performance.} 
% In both filter-on and filter-off settings, we report the success rate, defined as the fraction of episodes that reach within $\epsilon_g$ of the goal without any collision, the collision rate, defined as the fraction of episodes in which the robot collides with any obstacle, and the timeout rate which is the fraction of episodes that neither reach the goal or crash after $T_{max}$ timesteps. We also report the average time to cover the goal for successful episodes, and the executed trajectories' smoothness through jerk analysis.
In both filter-on and filter-off settings, we report the success, collision, and timeout rates. Timeout rate is the fraction of episodes that neither reach the goal nor collide within $T_{\max}$ steps. We also report the average number of steps to reach the goal for successful episodes and trajectory smoothness through jerk analysis.
 
% \textbf{Safety and reliance on the safety filter.} We evaluate the safety performance over three different axes. The first is the average filter correction magnitude $\|\mathcal{F}(\mathbf{x}, \mathbf{u}) - \mathbf{u}\|_2$ over executed steps, measuring the filter intervention. The second is the average CBF violation magnitude over executed steps, directly related to QP feasibility and constraint satisfaction. The third is compares success, collision and timeout rates between filter-on and filter-off deployments, which measures how much of the observed safety is provided by the filter rather than learned by the policy.

\textbf{Safety and reliance on the safety filter.} We report the average filter correction magnitude $\|\mathcal{F}(\mathbf{x},\mathbf{u})-\mathbf{u}\|_2$, average CBF violation magnitude, and success, collision, and timeout rates under filter-on and filter-off deployment. Together, these measure filter intervention, constraint satisfaction, and how much of the observed safety is provided by the filter rather than learned by the policy.

\section{Results and Analysis}
\label{sec:results}
For all training and evaluation results, we set $\Delta t=0.1$~s, $u_{\max}=2$~m/s$^2$, $N=5$, $T_{max}=120$, and $\epsilon_g=0.2$. We train for $5\times10^6$ environment steps on a 12$^\text{th}$-generation Intel Core i9-12900H CPU and an NVIDIA RTX 4070 Laptop GPU with $8$~GB of VRAM.
\subsection{Sample Efficiency and Seed Variability}
\begin{figure}[!t]
    \centering
    \includegraphics[width=\columnwidth, trim=0 0 0 0, clip]{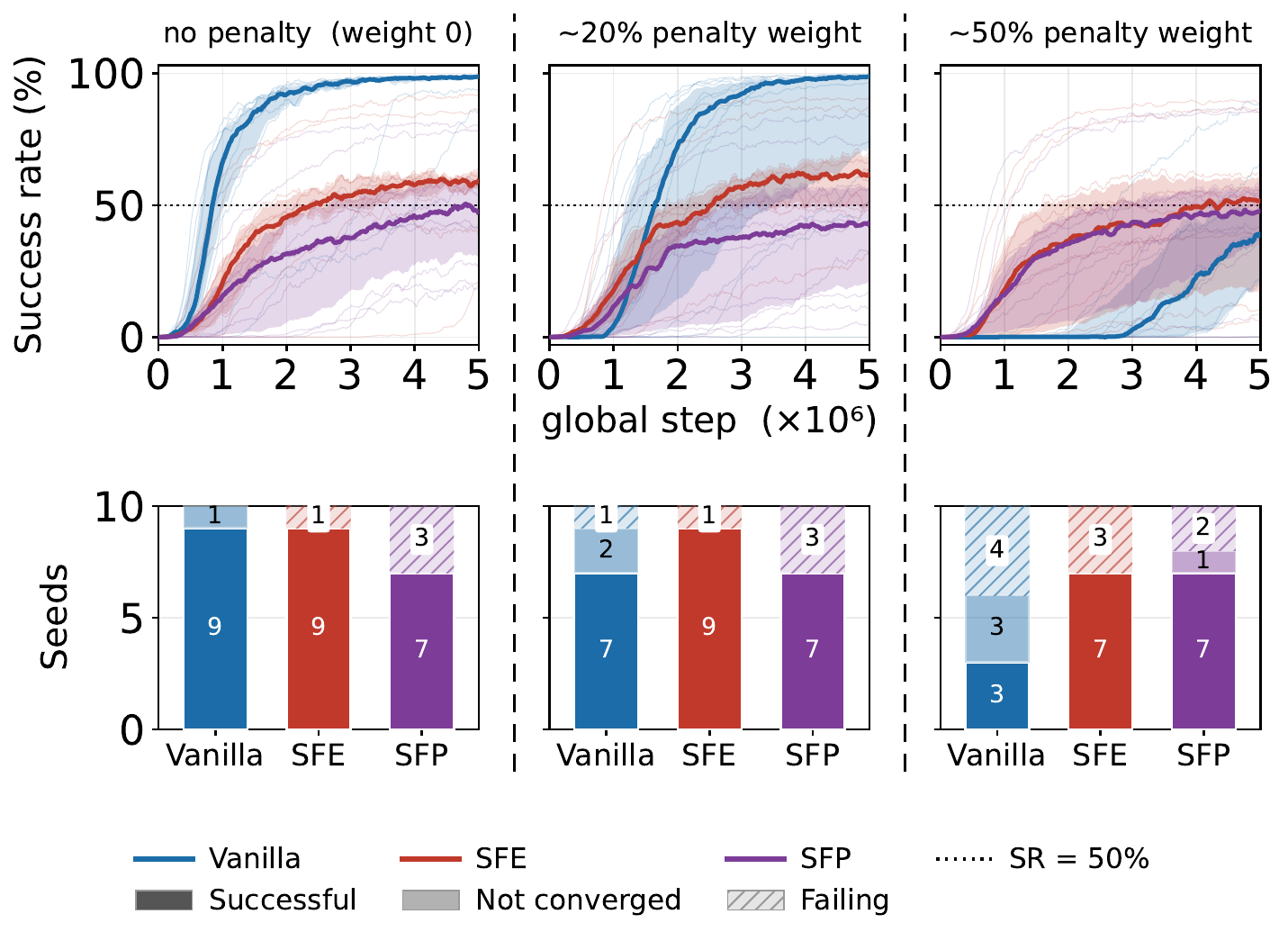}
    \caption{\textbf{Top}: Median and interquartile training success rates. \textbf{Bottom:} Seed-level training outcomes across variants. Each bar summarizes the 10 training seeds.}
    \label{fig:sample_eff_and_bad_seeds}
    \vspace{-20pt}
\end{figure}
We evaluate training behavior using \emph{sample efficiency} and \emph{seed variability}. Sample efficiency is measured using the 1000-point running-average success rate and steps to reach $50$\% success, while seed variability captures consistency across 10 training seeds. We classify a seed as failing if its mean success rate over the final $10\%$ of training is below $30\%$, and as not converged if its running-average success rate increases by more than $5\%$ over the same interval.

Figure~\ref{fig:sample_eff_and_bad_seeds} compares sample efficiency across the three framework families. Vanilla and Vanilla-CP20 reach 50\% success substantially earlier than the safety-filter variants. However, SFE is more sample efficient than SFP at zero and low auxiliary weight, while SFE-AP50 and SFP-AL50 become comparable at higher weight. Increasing the penalty weight generally reduces sample efficiency, with Vanilla being particularly sensitive to larger CP.

The variability across random training seeds shows a similar trend. Vanilla and SFE are most consistent without auxiliary penalties, while increasing CP or AP weight leads to greater variation in success across seeds. Figure~\ref{fig:sample_eff_and_bad_seeds} further quantifies this instability through the final seed-level outcomes. Vanilla-CP50 has the fewest consistently converged seeds, consistent with its poor sample efficiency. SFP remains highly sensitive to the training seed across all settings. This variability is also reflected in Fig.~\ref{fig:cover_page}, where different training seeds and auxiliary weights produce qualitatively distinct trajectories. This behavior is consistent with action aliasing, that is particularly detrimental to policy-level filtering~\cite{markgraf2025safe} and can reduce useful gradient information. Moreover, QP numerical variability can further add noise during differentiation. These effects are particularly relevant in dense environments, where the CBF constraints are frequently active.

Two effects explain these trends, both consequences of the underlying task conflict between goal reaching and safety: \emph{reward conflict} and \emph{exploration restriction}. The \emph{reward conflict} effect arises from the necessary compromise between goal reaching and safety, tuned by the penalty weight. Vanilla is particularly sensitive to this trade-off, where larger CP substantially reduces training efficiency and seed consistency, while SFE is less affected because the filter already enforces collision avoidance during interaction. The \emph{exploration restriction} effect arises from safety filtering itself, which limits exploration of low-reward collision regions and slows discovery of goal-reaching trajectories that pass through obstacles. This contrasts with settings where task and safety objectives are better aligned and safety filtering can improve sample efficiency~\cite{bejarano2024safety,kasaura2023benchmarking}.

\textbf{Overall, Vanilla is the most sample efficient at zero weight. Task conflict reduces the sample efficiency of safety filtering methods, and significantly impacts Vanilla's efficiency and consistency at higher weights. Surprisingly, SFP does not outperform SFE despite its differentiable gradient.}

\subsection{Wall-Clock Time}
Wall-clock performance is reported in Table~\ref{tab:steps_fps}. In total, $5\times10^6$ steps require approximately $0.47$ hrs for Vanilla, $1.17$ hrs for SFE, and $2.97$ hrs for SFP. Vanilla has the highest training throughput because it does not solve a QP during interaction. SFE incurs the cost of the execution-time QP, while SFP is substantially slower because the QP is differentiated during policy optimization. \textbf{Thus, in our setting, differentiating through the safety filter increases computational cost without improving sample efficiency.}

\begin{figure}[!t]
    \centering
    \includegraphics[width=\columnwidth, trim=0 0 0 0, clip]{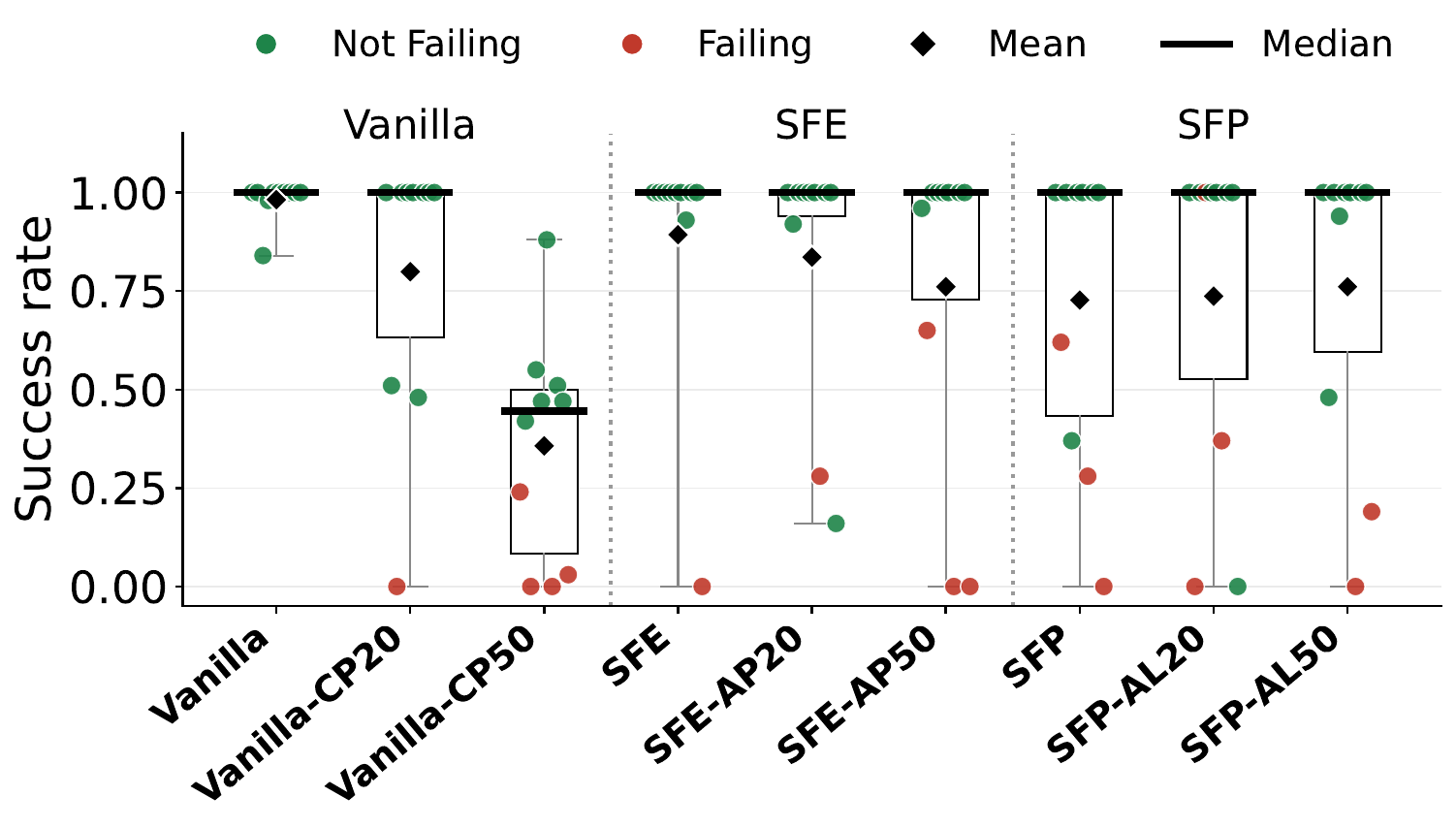}    
    % \vspace{2pt}
    % \includegraphics[width=\columnwidth, trim=0 0 0 0, clip]{images/plots/steps_to_goal_boxplot.pdf}
    \caption{Goal-reaching performance across variants and penalty weights. Success rate across training seeds over 100 fixed-seed evaluation layouts, with diamonds indicating the mean, green dots indicating non-failing seeds, and red dots indicating failing seeds.}
    \label{fig:eval_success_rate}
    \vspace{-20pt}
\end{figure}

% \begin{table}[t]
% \centering
% \caption{Mean number of steps to reach the goal across successful episodes under filter-on deployment.}
% \label{tab:steps_to_goal}
% \setlength{\tabcolsep}{7pt}
% \renewcommand{\arraystretch}{1.12}

% \begin{tabular}{lccc}
% \toprule
% \textbf{Weight} & \textbf{Vanilla (CP)} & \textbf{SFE (AP)} & \textbf{SFP (AL)} \\
% \midrule
% 0  & 78.92  & 76.72 & 79.89 \\
% 20 & 82.10  & 79.24 & 79.72 \\
% 50 & 108.55 & 81.51 & 80.82 \\
% \bottomrule
% \end{tabular}
% \vspace{-10pt}
% \end{table}

\begin{table}[t]
\centering
\caption{Mean steps to reach the goal across successful episodes under filter-on deployment and training throughput.}
\label{tab:steps_fps}
\setlength{\tabcolsep}{2.5pt}
\renewcommand{\arraystretch}{1.12}
\small

\begin{tabular}{@{}
c@{\hspace{16pt}}
c@{\hspace{16pt}}
c@{\hspace{16pt}}
c
|
c@{\hspace{8pt}}
c@{\hspace{8pt}}
c
@{}}
\toprule
\multicolumn{4}{c|}{\textbf{Steps to Goal}} &
\multicolumn{3}{c}{\textbf{Training FPS $(\mathrm{steps/s})$}} \\
\midrule
\textbf{Weight} &
\textbf{Vanilla} &
\textbf{SFE} &
\textbf{SFP} &
\textbf{Vanilla} &
\textbf{SFE} &
\textbf{SFP} \\
\midrule

0  & 78.92  & 76.72 & 79.89 &
\multirow{3}{*}{3119} &
\multirow{3}{*}{1206} &
\multirow{3}{*}{469} \\

20 & 82.10  & 79.24 & 79.72 & & & \\

50 & 108.55 & 81.51 & 80.82 & & & \\

\bottomrule
\end{tabular}
\vspace{-10pt}
\end{table}

\subsection{Goal-Reaching Performance}
\label{subsec:goal_results}
We report the mean and quartiles of the filter-on success rate across seeds in Fig.~\ref{fig:eval_success_rate}.

Except for Vanilla-CP50, all variants achieve a median success rate of $1.0$, with the primary differences arising in seed variance. Collisions are negligible across all runs, with most failures being timeouts. At low weights, Vanilla and SFE show strong seed consistency, with SFE achieving a higher mean success rate than Vanilla at $20$\% weight, while both generally outperform SFP at zero and low weights. As the conflict between goal-reaching and safety intensifies with weight, Vanilla's rank reverses entirely, from best to worst, while SFE stays relatively consistent with a smaller degradation. At high weight, SFE-AP50 and SFP-AL50 achieve comparable performance.

At CP50, Vanilla policies often become slow and conservative, leading to frequent timeouts and reflecting the reward-conflict effect observed during training. SFE and SFP also follow the same weight-sensitivity patterns observed during training, with SFE remaining more robust to tuning and SFP remaining seed-sensitive despite AL50's partial recovery. Low-performing deployment seeds often also struggle during training, suggesting that deployment variability is largely established during learning.

Among successful episodes, Table~\ref{tab:steps_fps} shows that most variants require a similar number of steps to reach the goal, while Vanilla-CP50 requires substantially more.

\textbf{The main difference in goal-reaching performance therefore lies in the reliability across seeds, rather than the median success rate or time to reach the goal. While Vanilla rapidly degrades with increasing weights, SFE maintains relatively consistent performance, and achieves the highest mean success rate at $\mathbf{20}$\% weight. This dependence on the severity of the task conflict is consistent with the training results.}
% Among successful episodes, completion time varies much less. 
% TODO: Add the goal-completion-steps figure and reference it here.\nThe completion-time results show that Vanilla, SFE, and SFP variants cluster around similar median values, with the strongest configurations requiring roughly 75--77 steps. Vanilla+CP50 is the clear exception and requires substantially longer. The main task-performance difference is therefore whether a seed reliably reaches the goal, rather than how quickly a successful policy completes the task.

\subsection{Safety and Filter Reliance} \label{subsec:safety_results}
% \begin{figure}[!t]
%     \centering
%     \includegraphics[width=\columnwidth, trim=0 0 0 0, clip]{images/plots/cbf_violation_trend_band.pdf}
%     \caption{}
%     \label{fig:cbf_violation}
%     % \vspace{-5pt}
% \end{figure}
% \begin{figure}[!t]
%     \centering
%     \includegraphics[width=\columnwidth, trim=0 0 0 0, clip]{images/plots/correction_magnitude_trend_band.pdf}
%     \caption{}
%     \label{fig:correction_mag}
%     % \vspace{-5pt}
% \end{figure}

% \begin{figure}[!t]
%     \centering
%     \begin{subfigure}{0.8\columnwidth}
%         \centering
%         \includegraphics[width=\columnwidth, trim=0 32 0 0, clip]{images/plots/cbf_violation_trend_band.pdf}
%         \caption{ECBF violation across penalty weights.}
%         \label{fig:cbf_violation}
%     \end{subfigure}
%     \par\vspace{10pt}
%     \begin{subfigure}{0.8\columnwidth}
%         \centering
%         \includegraphics[width=\columnwidth, trim=0 0 0 0, clip]{images/plots/correction_magnitude_trend_band.pdf}
%         \caption{Correction magnitude across penalty weights.}
%         \label{fig:correction_mag}
%     \end{subfigure}
%     \caption{Safety and filter-reliance metrics across penalty weights.}
%     \label{fig:safety_filter_reliance}
% \end{figure}

\begin{figure}[!t]
    \centering
    \includegraphics[width=\columnwidth]{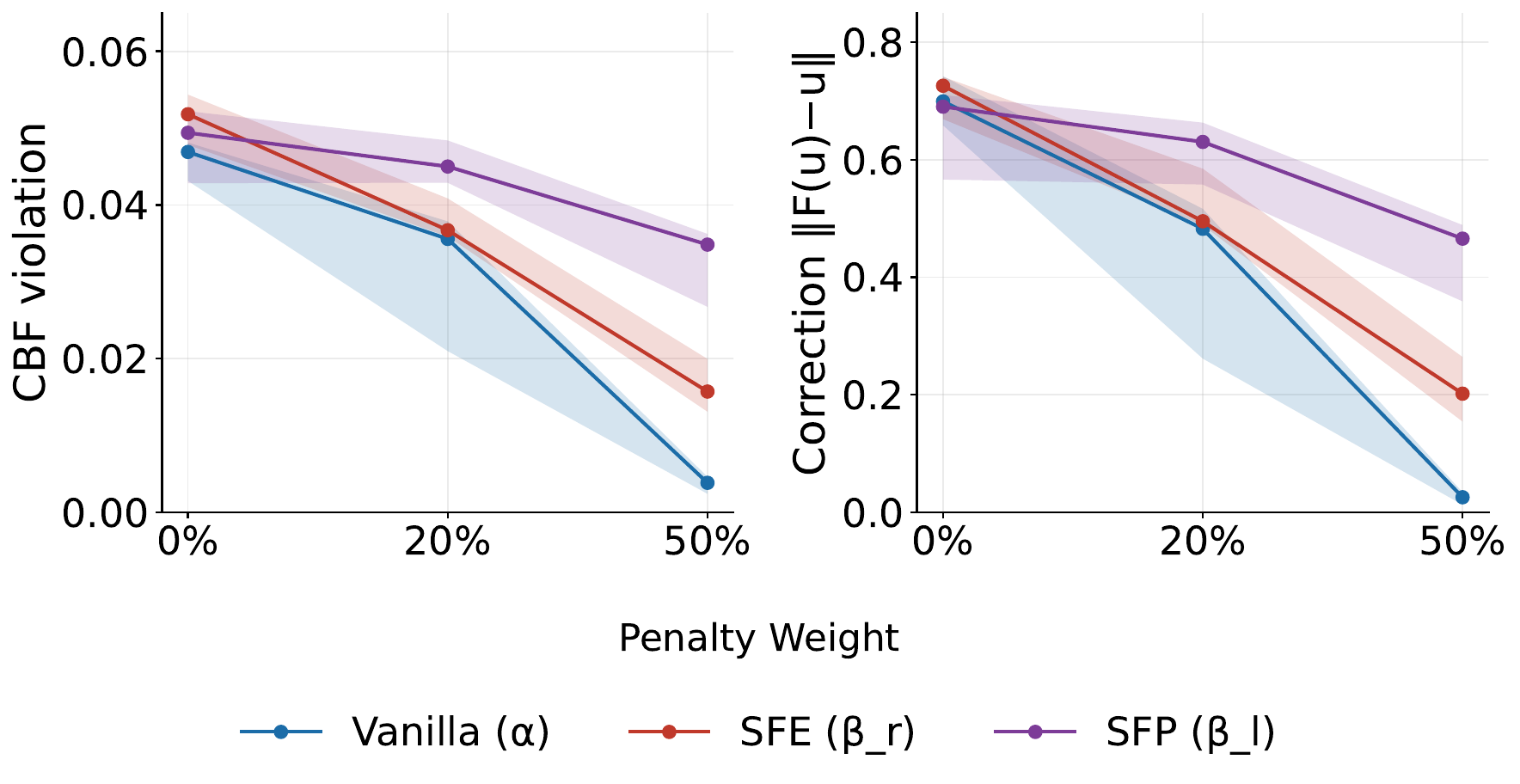}
    \caption{Safety and filter-reliance metrics across penalty weights. 
    \textbf{Left}: mean ECBF violation. \textbf{Right}: mean correction magnitude applied by the safety filter. 
    % Median and interquartile range across seeds are reported for both.
    }
    %Increasing the penalty weight generally reduces both quantities, indicating that the learned policy produces actions that better satisfy the ECBF condition and require less filter intervention.}
    \label{fig:safety_filter_reliance}
    \vspace{-15pt}
\end{figure}

\begin{figure}[!t]
    \centering
    \includegraphics[width=\columnwidth, trim=0 0 0 0, clip]{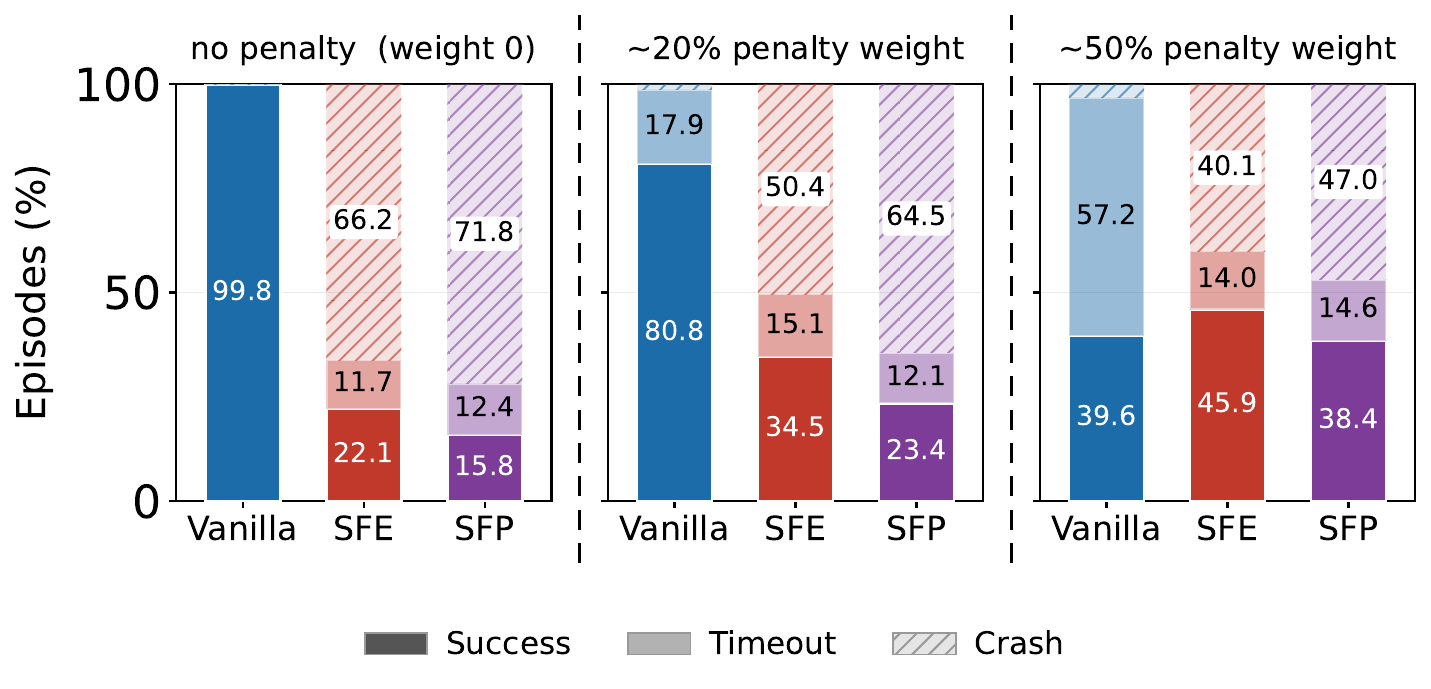}
    \caption{Filter-off evaluation success rates across variants.
    % Increasing AP or AL improves filter-off success for SFE and SFP and reduces crashes, whereas increasing CP substantially degrades Vanilla performance, primarily through increased timeouts.
    }
    \label{fig:filteroff_perf}
    \vspace{-20pt}
\end{figure}
We first analyze the safety performance of the variants in the filter-on deployment. Figure~\ref{fig:safety_filter_reliance} shows that increasing CP, AP, or AL consistently reduces both the average ECBF constraint violation and average action correction magnitude. Thus, stronger safety weighting shifts the policy toward actions that require less filter intervention and better satisfy the ECBF condition, thereby improving QP feasibility and reducing the slack value in Eq.~\eqref{eq:cbf_qp}. At low weight, Vanilla and SFE achieve similar performance for both metrics. 
%The remaining ECBF violations are expected due the soft formulation in Eq.~\eqref{eq:cbf_qp}, where the shared slack allows constraint relaxation when strict satisfaction conflicts with the control limits, as well as occasional infeasibility arising from the discretized dynamics.

\textbf{Lower correction magnitude, however, does not necessarily imply that the policy can operate reliably without the filter.} Figure~\ref{fig:filteroff_perf} evaluates all policies without any filter. Vanilla achieves a $99.8$\% success rate without a penalty. Increasing CP reduces its success to $80.8$\% and $39.6$\% for CP20 and CP50, but the collision rates remain low at approximately $1.3$\% and $3.2$\%, failures being primarily due to timeouts.
In contrast, SFE and SFP show poor filter-off behavior with collision-dominated failures. 
% SFE's success improves from 22\% to 46\% as AP increases and the collision rate decreases partially. SFP follows the same trend but remains slightly worse overall, with success rising from 16\% to 38\% as AL increases. 
However, both improve with stronger auxiliary weighting, with SFE success increasing from $22$\% to $46$\% and SFP success increasing from 16\% to 38\%.
Despite these improvements, both high-weight variants perform substantially worse than Vanilla without a filter, indicating strong dependence on the safety filter. This is consistent with the \emph{exploration-restriction} effect, as filtered policies are not exposed to the same unsafe state-action distribution during training, preventing them from learning safety independently of the filter.

% These results reveal two distinct axes of filter reliance. The first is \emph{CBF compliance and intervention requirement}, captured by ECBF violation and correction magnitude. The second is \emph{operational dependence}, captured by the performance drop when the filter is removed. The two are not equivalent: SFE and Vanilla require similar corrections at low weight, yet SFE loses most of its performance without the filter. Similarly, a small nonzero ECBF violation under filtered deployment does not necessarily produce a geometric collision. Both views are therefore needed to distinguish safety learned by the actor from safety supplied by the filter.
These results reveal two distinct axes of filter reliance: \emph{CBF compliance} and \emph{operational dependence}. CBF compliance captures how closely the policy satisfies the ECBF condition and how much filter intervention is required, while operational dependence captures the performance drop when the filter is removed. The two are not equivalent. At low weight, SFE and Vanilla require similar correction magnitudes, yet SFE loses most of its performance without the filter. Similarly, small residual ECBF violations under filtered deployment do not necessarily result in collisions. Therefore, both axes are needed to distinguish safety learned by the actor from safety supplied by the filter.

\textbf{CBF compliance and operational filter dependence are distinct safety properties. SFE and Vanilla show comparable CBF compliance under filter-on deployment, but SFE remains strongly dependent on the filter.}

\subsection{Trajectory Smoothness}
\label{subsec:qualitative_results}
% \begin{figure}[!t]
%     \centering
%     \includegraphics[width=\columnwidth, trim=0 0 0 0, clip]{images/plots/jerk_on_only_mean.pdf}
%     \caption{Mean trajectory jerk across variants under filter-on deployment. Safety-filter variants generally produce smoother trajectories than Vanilla, while stronger CP or AP weighting further reduces jerk.}
%     \label{fig:jerk_on}
%     % \vspace{-5pt}
% \end{figure}
\begin{table}[t]
\centering
\caption{Mean trajectory jerk ($\mathrm{m/s^3}$) across variants under filter-on deployment. Safety-filter variants generally produce smoother trajectories than Vanilla.
% , while stronger CP or AP weighting further reduces jerk.
}\label{tab:jerk}
\setlength{\tabcolsep}{7pt}
\renewcommand{\arraystretch}{1.12}

\begin{tabular}{lccc}
\toprule
\textbf{Weight} & \textbf{Vanilla (CP)} & \textbf{SFE (AP)} & \textbf{SFP (AL)} \\
\midrule
0  & 6.40 & 5.46 & 5.14 \\
20 & 5.91 & 4.68 & 5.19 \\
50 & 3.74 & 3.71 & 4.95 \\
\bottomrule
\end{tabular}
\vspace{-10pt}
\end{table}

% TODO: Add the qualitative-trajectory figure and reference it here.\nRepresentative trajectories visualize representative best- and worst-seed policies in one of the most difficult obstacle layouts. For the worst seeds, Vanilla is the only variant that still reaches the goal; all other variants time out. The filtered policies also show less direct motion near the goal, even after the final obstacle no longer blocks the path. This is consistent with the exploration-restriction effect and with the failing or not-yet-converged seeds in Fig.~\ref{fig:bad_seed}: these policies have learned useful obstacle-avoidance behavior but not a reliable goal-reaching strategy.

% For the best seeds, all families produce successful trajectories, but their motion differs. Vanilla is visibly the least smooth, consistent with Fig.~\ref{fig:jerk_on}. Vanilla and SFP also produce longer paths than SFE while reaching the goal in similar time, implying higher velocities. The qualitative results therefore support the aggregate metrics and show that similar success rates can mask substantial differences in trajectory quality and filter interaction.

Table~\ref{tab:jerk} evaluates trajectory smoothness by reporting the mean jerk of executed trajectories with filter-on deployment. Vanilla and Vanilla-CP20 have the highest mean jerk, producing more aggressive trajectories than the safety-filter variants at zero and low weight. Vanilla-CP50 is also smooth, but largely because the policy often stalls and fails to complete the task. In contrast, SFE-AP50 achieves comparable smoothness while retaining competitive success. 
%Smoothness must therefore be interpreted together with task performance rather than in isolation.

\subsection{Discussion}
\label{subsec:discussion}
Taken together, no CBF integration strategy uniformly dominates across metrics. The relative value of each strategy depends on the trade-off between task completion and safety, affecting each method differently. In the Vanilla and SFE families, stronger safety weighting acts directly through the reward structure, producing reward conflict, more harmful to Vanilla than SFE. In SFE and SFP, filtering alters the training state-action distribution, producing exploration restriction. 
% As auxiliary weight increases, the ranking shifts. Vanilla is strongest at zero weight but degrades most sharply, while SFE and SFP become comparable at high weight.
At zero weight, Vanilla leads in training and goal-reaching performance, but degrades most sharply as the auxiliary weight increases, while SFE and SFP become comparable at high weight.

\textbf{Among the tested configurations, SFE-AP20 provides the strongest overall compromise.} With a median filter-on success rate of $100$\%, it is more seed-consistent than Vanilla-CP20 while achieving comparable reduction in both ECBF violation and correction magnitude. It also avoids the training cost and seed sensitivity observed for SFP when differentiating through the QP. SFE's main limitation is operational dependence, as removing the filter causes a large increase in collisions despite low filter intervention.

\textbf{Vanilla is a strong option when filter-free deployment and training cost are priorities.} It provides the highest sample and wall-clock efficiency, and learns behavior that remains safe when executed directly. Its trade-offs are stronger sensitivity to CP tuning and more aggressive, jerkier trajectories. Thus, reward-only training can be competitive with safety-filter approaches when the conflict between goal-seeking and safety objectives is mild.

SFP achieves competitive filter-on success, particularly at higher AL weight, but remains seed-sensitive and costly to train. This is consistent with the action-aliasing analysis in~\cite{markgraf2025safe,kasaura2023benchmarking}, showing that environment-level filtering can match differentiable policy-level filtering at lower training cost. 
% \textbf{In our dense navigation setting, differentiating through the CBF-QP is therefore not sufficient to provide an advantage over SFE; policy architectures that preserve more useful gradient information may be needed, as proposed in~\cite{markgraf2025safe}.}
\textbf{In our dense navigation setting, differentiating through the CBF-QP does not provide an advantage over SFE, suggesting that policy architectures that preserve more informative gradients, as proposed in~\cite{markgraf2025safe}, may be needed.}

Finally, our filter-off results provide insight beyond prior CBF-navigation comparisons. ~\cite{yang2025cbf} reported that combining environment-level filtering with CBF-based reward shaping maintains a high filter-off success rate in simpler obstacle layouts. We observe a partial improvement with AP, but a high weight of $50\%$ still does not recover a $50\%$ filter-off success rate in our dense cluttered environments. \textbf{This suggests that the benefit of dual reward-and-filter approaches depends on the interaction between environment difficulty, exploration restriction, and safety-weight tuning.}

% \subsection{task performance at deployment - 100 tests and 10 seeds, depending on obs complexities}
% for each obs density (maybe 3 scenarios), all methods with filter on
% - goal reaching success
% - collision rate (mentioning that it is small percentage of failures because infeasibilities issue)
% - distance traveled
% \subsection{task performance at deployment - 100 tests and 10 seeds, depending on cbf gains}
% for each cbf gains (maybe 3), all methods with filter on
% - goal reaching success
% - collision rate (mentioning that it is small percentage of failures because infeasibilities issue)
% - distance traveled
% TBD: x axis should be either methods or cbf gains
% \subsection{does the policy learn the safety or not/ reliance on the safety filter}
% practical to study it: perf without filter after training
% - collision rate
% - success rate 
% - visualizations of trajectory quality + smoothness delta u (optional) or how well does it fit a spline (on pos, vel or u)
% \subsection{training perf: sample efficiency and seed sensitivity, wall clock time}
% one or two figures with training curves + table for training time

% \subsection{discussions}

\section{Conclusion}
% In this paper, we presented a comparative study of where and how CBFs can be integrated into safe reinforcement learning for robot navigation. We evaluated reward-based CBF penalties, environment-level safety filtering, and differentiable policy-level filtering, together with augmented variants that penalize safety-filter intervention. Through a comprehensive evaluation of training efficiency, convergence, task performance, safety, filter reliance, and trajectory smoothness, we show that no integration strategy uniformly dominates across all metrics. Instead, their relative performance depends strongly on the conflict between goal reaching and safety. Environment-level filtering with a moderate action penalty provides the strongest overall compromise in our setting, while Vanilla PPO remains attractive when computational efficiency and deployment without a safety filter are important. Differentiable policy-level filtering achieves competitive task performance but introduces greater training cost and seed sensitivity without providing a clear advantage over environment-level filtering. Finally, our results show that reduced CBF violation and filter intervention do not necessarily imply reduced operational dependence on the safety filter, highlighting the importance of evaluating both properties when comparing safe RL methods.

In this paper, we presented a systematic comparison of CBF-based reward penalties, environment-level safety filtering, and differentiable policy-level filtering, together with augmented variants that penalize safety-filter intervention for safe robot navigation. Across training efficiency, convergence, task performance, safety, filter reliance, and trajectory smoothness, no strategy uniformly dominates, and relative performance depends strongly on the conflict between goal reaching and safety priorities. Environment-level filtering with a moderate action penalty provides the strongest overall compromise in our setting, while Vanilla PPO remains attractive for computational efficiency and filter-free deployment. Differentiable policy-level filtering introduces greater training cost and seed sensitivity without a clear advantage over environment-level filtering. Finally, reduced CBF violation and filter intervention do not necessarily imply reduced operational dependence on the safety filter, highlighting the importance of evaluating both properties. Future work will evaluate the sensitivity of these findings to different CBF gain values and extend the comparative study to other safety-filtering approaches.
%%%%%%%%%%%%%%%%%%%%%%%%%%%%%%%%%%%%%%%%%%%%%%%%%%%%%%%%%%%%%%%%%%%%%%%%%%%%%%%%

% \clearpage

\bibliographystyle{IEEEtran}
\bibliography{references}

@IEEEtranBSTCTL{IEEEexample:BSTcontrol,
  CTLuse_article_number     = "yes",
  CTLuse_paper              = "yes",
  CTLuse_forced_etal        = "no",
  CTLmax_names_forced_etal  = "10",
  CTLnames_show_etal        = "1",
  CTLuse_alt_spacing        = "yes",
  CTLalt_stretch_factor     = "4",
  CTLdash_repeated_names    = "yes",
  CTLname_format_string     = "{f.~}{vv~}{ll}{, jj}",
  CTLname_latex_cmd         = ""
}

@article{markgraf2025safe,
  author  = {Markgraf, Hannah and Sawant, Shambhuraj and Krasowski, Hanna and Sch{\"a}fer, Lukas and Gros, Sebastien and Althoff, Matthias},
  title   = {Safe Reinforcement Learning Using Action Projection: Safeguard the Policy or the Environment?},
  journal = {Transactions on Machine Learning Research},
  year    = {2026}
}

@article{kasaura2023benchmarking,
  author  = {Kasaura, Kazumi and Miura, Shuwa and Kozuno, Tadashi and Yonetani, Ryo and Hoshino, Kenta and Hosoe, Yohei},
  title   = {Benchmarking Actor-Critic Deep Reinforcement Learning Algorithms for Robotics Control with Action Constraints},
  journal = {{IEEE} Robotics and Automation Letters},
  volume  = {8},
  number  = {8},
  pages   = {4449--4456},
  year    = {2023}
}

@inproceedings{ames2019control,
  author    = {Ames, Aaron D. and Coogan, Samuel and Egerstedt, Magnus and Notomista, Gennaro and Sreenath, Koushil and Tabuada, Paulo},
  title     = {Control Barrier Functions: Theory and Applications},
  booktitle = {18th European Control Conference ({ECC})},
  pages     = {3420--3431},
  year      = {2019}
}

@article{yang2025cbf,
  author  = {Yang, Lizhi and Werner, Blake and {de Sa}, Massimiliano and Ames, Aaron D.},
  title   = {{CBF-RL}: Safety Filtering Reinforcement Learning in Training with Control Barrier Functions},
  journal = {arXiv preprint arXiv:2510.14959},
  year    = {2025}
}

@article{wang2026reinforcement,
  author  = {Wang, Xinyi and Kim, Taekyung and Hoxha, Bardh and Fainekos, Georgios and Panagou, Dimitra},
  title   = {Reinforcement Learning for Risk Adaptation via Differentiable {CVaR} Barrier Functions},
  journal = {arXiv preprint arXiv:2605.21257},
  year    = {2026}
}

@article{emam2022safe,
  author  = {Emam, Yousef and Notomista, Gennaro and Glotfelter, Paul and Kira, Zsolt and Egerstedt, Magnus},
  title   = {Safe Reinforcement Learning Using Robust Control Barrier Functions},
  journal = {{IEEE} Robotics and Automation Letters},
  volume  = {10},
  number  = {3},
  pages   = {2886--2893},
  year    = {2022}
}

@article{xu2026beyond,
  author  = {Xu, Jianye and Alrifaee, Bassam},
  title   = {Beyond Safety Filtering: Control Barrier Function-Informed Reinforcement Learning for Connected and Automated Vehicles},
  journal = {arXiv preprint arXiv:2605.16894},
  year    = {2026}
}

@article{hua2025synthesizing,
  author  = {Hua, Changchun and Zhang, Hainan and Chen, Jiannan and Luo, Xi},
  title   = {Synthesizing Control Barrier Functions with Artificial Potential Fields for Safe Reinforcement Learning},
  journal = {{IEEE} Transactions on Systems, Man, and Cybernetics: Systems},
  volume  = {55},
  number  = {8},
  pages   = {5116--5125},
  year    = {2025}
}

@inproceedings{jabbari2024novel,
  author    = {Jabbari, Fatemeh and Samsami, Reza and Arefi, Mohammad Mehdi},
  title     = {A Novel Online Safe Reinforcement Learning with Control Barrier Function Technique for Autonomous Vehicles},
  booktitle = {10th International Conference on Control, Instrumentation and Automation ({ICCIA})},
  pages     = {1--6},
  year      = {2024}
}

@inproceedings{xie2025certificated,
  author    = {Xie, Junjun and Zhao, Shuhao and Hu, Liang and Gao, Huijun},
  title     = {Certificated Actor-Critic: Hierarchical Reinforcement Learning with Control Barrier Functions for Safe Navigation},
  booktitle = {{IEEE} International Conference on Robotics and Automation ({ICRA})},
  pages     = {5482--5488},
  year      = {2025}
}

@article{chen2024collision,
  author  = {Chen, Hong and Huang, Dan and Wang, Chenggang and Ding, Lu and Song, Lei and Liu, Hongtao},
  title   = {Collision-Free Path Planning for Multiple Drones Based on Safe Reinforcement Learning},
  journal = {Drones},
  volume  = {8},
  number  = {9},
  pages   = {481},
  year    = {2024}
}

@article{guo2025risk,
  author  = {Guo, Bingbing and Wang, Guina and Chen, Yiyang and Gao, Yue and Xie, Qian},
  title   = {Risk-Aware Reinforcement Learning with Dynamic Safety Filter for Collision Risk Mitigation in Mobile Robot Navigation},
  journal = {Sensors},
  volume  = {25},
  number  = {17},
  pages   = {5488},
  year    = {2025}
}

@article{chen2026sea,
  author  = {Chen, Shiyi and Yang, Mingye and Mao, Haiyan and Zhang, Jiaqi and Liu, Haiyi and He, Shuheng and Zhang, Debing and Qiu, Zihao and Zhang, Chun},
  title   = {{SEA-Nav}: Efficient Policy Learning for Safe and Agile Quadruped Navigation in Cluttered Environments},
  journal = {arXiv preprint arXiv:2603.09460},
  year    = {2026}
}

@inproceedings{pereira2021safe,
  author    = {Pereira, Marcus and Wang, Ziyi and Exarchos, Ioannis and Theodorou, Evangelos},
  title     = {Safe Optimal Control Using Stochastic Barrier Functions and Deep Forward-Backward {SDE}s},
  booktitle = {Conference on Robot Learning ({CoRL})},
  pages     = {1783--1801},
  year      = {2021}
}

@inproceedings{song2022safe,
  author    = {Song, Lixing and Ferderer, Luke and Wu, Shaoen},
  title     = {Safe Reinforcement Learning for {LiDAR}-Based Navigation via Control Barrier Function},
  booktitle = {21st {IEEE} International Conference on Machine Learning and Applications ({ICMLA})},
  pages     = {264--269},
  year      = {2022}
}

@article{bejarano2024safety,
  author  = {Bejarano, Federico Pizarro and Brunke, Lukas and Schoellig, Angela P.},
  title   = {Safety Filtering While Training: Improving the Performance and Sample Efficiency of Reinforcement Learning Agents},
  journal = {{IEEE} Robotics and Automation Letters},
  volume  = {10},
  number  = {1},
  pages   = {788--795},
  year    = {2024}
}

@article{gu2024review,
  author  = {Gu, Shangding and Yang, Long and Du, Yali and Chen, Guang and Walter, Florian and Wang, Jun and Knoll, Alois},
  title   = {A Review of Safe Reinforcement Learning: Methods, Theories, and Applications},
  journal = {{IEEE} Transactions on Pattern Analysis and Machine Intelligence},
  volume  = {46},
  number  = {12},
  pages   = {11216--11235},
  year    = {2024}
}

@article{kushwaha2025review,
  author  = {Kushwaha, Dhruv Singh and Biron, Zoleikha Abdollahi},
  title   = {A Review on Safe Reinforcement Learning Using {Lyapunov} and Barrier Functions},
  journal = {arXiv preprint arXiv:2508.09128},
  year    = {2025}
}

@article{peng2023design,
  author  = {Peng, Chi and Liu, Xiaoma and Ma, Jianjun},
  title   = {Design of Safe Optimal Guidance with Obstacle Avoidance Using Control Barrier Function-Based Actor-Critic Reinforcement Learning},
  journal = {{IEEE} Transactions on Systems, Man, and Cybernetics: Systems},
  volume  = {53},
  number  = {11},
  pages   = {6861--6873},
  year    = {2023}
}

@article{xiaobarriernet,
  author  = {Xiao, Wei and Wang, Tsun-Hsuan and Hasani, Ramin and Chahine, Makram and Amini, Alexander and Li, Xiao and Rus, Daniela},
  title   = {{BarrierNet}: Differentiable Control Barrier Functions for Learning of Safe Robot Control},
  journal = {{IEEE} Transactions on Robotics},
  volume  = {39},
  number  = {3},
  pages   = {2289--2307},
  year    = {2023},
  doi     = {10.1109/TRO.2023.3249564}
}

@inproceedings{zhao2026control,
  author    = {Zhao, Jiachi and Xu, Qianyin and Yang, Lidong},
  title     = {Control Barrier Function-Based Reinforcement Learning for Safe Microrobot Autonomous Navigation},
  booktitle = {20th {IEEE} International Conference on Control and Automation ({ICCA})},
  pages     = {1526--1531},
  year      = {2026}
}

@inproceedings{cheng2023safe,
  author    = {Cheng, Yikun and Zhao, Pan and Hovakimyan, Naira},
  title     = {Safe and Efficient Reinforcement Learning Using Disturbance-Observer-Based Control Barrier Functions},
  booktitle = {5th Annual Learning for Dynamics and Control Conference ({L4DC})},
  pages     = {104--115},
  year      = {2023}
}

@article{yang2022safe,
  author  = {Yang, Yue and Chen, Letian and Gombolay, Matthew},
  title   = {Safe Inverse Reinforcement Learning via Control Barrier Function},
  journal = {arXiv preprint arXiv:2212.02753},
  year    = {2022}
}

@article{wang2026risk,
  author  = {Wang, Junxiao and Chen, Haochi and Wang, Kunkun and Gao, Le and Yang, Jun},
  title   = {Risk Perception Based Safe Reinforcement Learning Navigation for Mobile Robots in Multi-Dynamic Obstacles Environments},
  journal = {{IEEE} Transactions on Automation Science and Engineering},
  year    = {2026}
}

@article{zhang2025adaptive,
  author  = {Zhang, Fei and Yang, Guang-Hong},
  title   = {Adaptive Safety-Certified Reinforcement Learning for Constrained Optimal Control of Autonomous Robots with Uncertainties},
  journal = {{IEEE} Internet of Things Journal},
  volume  = {12},
  number  = {13},
  pages   = {23154--23168},
  year    = {2025}
}

@article{schulman2017proximal,
  author  = {Schulman, John and Wolski, Filip and Dhariwal, Prafulla and Radford, Alec and Klimov, Oleg},
  title   = {Proximal Policy Optimization Algorithms},
  journal = {arXiv preprint arXiv:1707.06347},
  year    = {2017}
}

@inproceedings{kalaria2025disturbance,
  author    = {Kalaria, Dvij and Lin, Qin and Dolan, John M.},
  title     = {Disturbance Observer-Based Control Barrier Functions with Residual Model Learning for Safe Reinforcement Learning},
  booktitle = {{IEEE/RSJ} International Conference on Intelligent Robots and Systems ({IROS})},
  pages     = {2345--2351},
  year      = {2025}
}

@inproceedings{amos2017optnet,
  author    = {Amos, Brandon and Kolter, J. Zico},
  title     = {{OptNet}: Differentiable Optimization as a Layer in Neural Networks},
  booktitle = {International Conference on Machine Learning ({ICML})},
  pages     = {136--145},
  year      = {2017}
}

@inproceedings{chen2021enforcing,
  author    = {Chen, Bingqing and Donti, Priya L. and Baker, Kyri and Kolter, J. Zico and Berg{\'e}s, Mario},
  title     = {Enforcing Policy Feasibility Constraints Through Differentiable Projection for Energy Optimization},
  booktitle = {Proceedings of the Twelfth {ACM} International Conference on Future Energy Systems},
  pages     = {199--210},
  year      = {2021}
}

\end{document}